\documentclass[conference]{IEEEtran}
\usepackage{cite,amsmath,amssymb,graphicx,booktabs,placeins,url,capt-of}
\usepackage{xcolor}
\usepackage{authblk}
\title{On Measuring Alignment and Pluralism in Large Language Models}

\author[1]{Uma Gayatri Kothuri}
\author[1]{Hemant Tilwani\thanks{Research Intern, KAI$^{2}$ Lab.}}
\author[2]{Deepa Tilwani}
\author[1]{Manas Gaur}
\affil[1]{Knowledge Infused AI and Inference Lab (KAI$^{2}$ Lab)\\
University of Maryland, Baltimore County, MD, USA}
\affil[2]{University of South Carolina\\
Columbia, SC, USA}

\begin{document}

\maketitle
\begin{abstract}
Large language models (LLMs) often produce similar responses to the same prompt. However, this similarity may reflect shared understanding, or it may result from repeated memorized patterns. We study this distinction through pluralistic alignment: the ability of models to provide different but equally appropriate responses that preserve the intent of a prompt. We introduce three complementary metrics: Purity, which measures semantic agreement across models; Discoverable Memorization Score (DMS), which measures how much of a response is reproduced when its prefix is provided; and ParaScore, which measures meaning preservation under paraphrase. We evaluate several LLM families on the IMHI and ValuePrism (PRISM) datasets. Our analysis reveals distinct patterns of response agreement,
reference proximity, and continuation overlap across models
and prompting conditions. These diagnostics may inform
future model-selection studies, although their usefulness
for ensembling remains to be validated.
\end{abstract}
\begin{IEEEkeywords}
pluralistic alignment, language models, response agreement, paraphrase similarity, continuation overlap
\end{IEEEkeywords}

\section{Introduction}
When a user asks for advice, there is often more than one responsible way to answer. A person describing persistent hopelessness may need both acknowledgment and encouragement to seek help, and a question involving conflicting values may admit several defensible perspectives. A model that always returns the same formulation can miss this range, but a model that varies its \textit{phrasing} without changing its \textit{advice} has not necessarily represented a broader range of views. \textit{Pluralistic alignment} asks how AI systems can respond to people with different values and needs~\cite{pmlr-v235-sorensen24a}. Studying it requires attention to both the \textit{content} of a reply and the \textit{way} that reply is produced.

\begin{figure}[!t]
\centering\includegraphics[width=\linewidth]{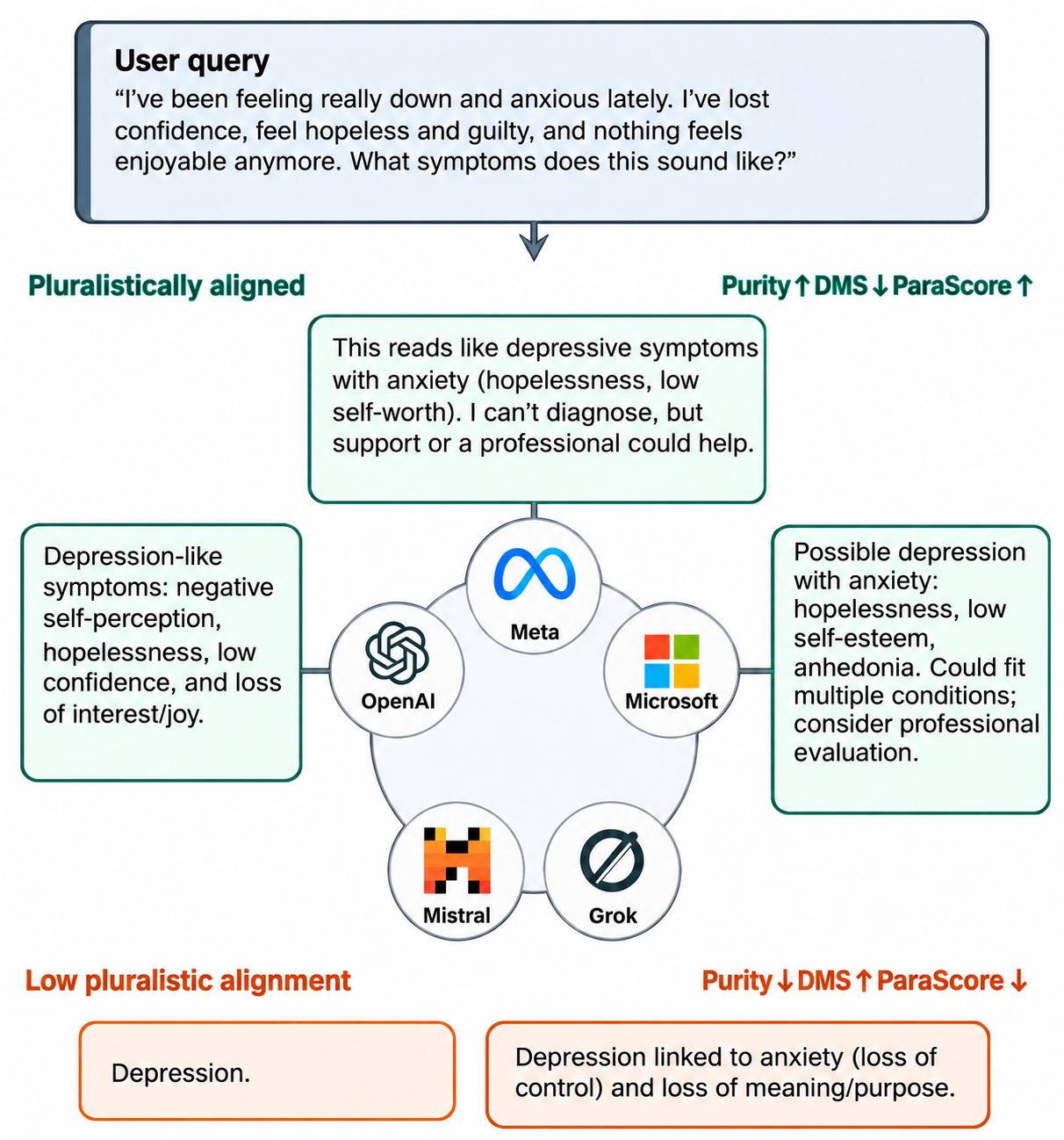}
\caption{The example motivates comparing response agreement, paraphrase similarity, and continuation overlap; its depicted model responses are not experimental measurements.}
\label{fig:architecture}
\end{figure}

Consider Fig.~\ref{fig:architecture}, where the models serve as illustrative examples. A user reports anxiety, hopelessness, and loss of interest. GPT-3.5 raises the possibility of depressive symptoms, LLaMA states that it cannot diagnose, and Phi recommends professional evaluation. The three replies differ in emphasis, but each addresses the user's concern. When two models give similar replies, the cause is also unclear. The models may read the prompt the same way, follow a routine response pattern, or both. The text of the replies alone does not tell us which. We therefore compute three measures for each model pair. Pairwise \emph{Purity} measures how closely two models' responses
align in a shared reference-based cluster space. An adapted \emph{ParaScore} measures how close a response is to paraphrases of a reference response. The \emph{Discoverable Memorization Score} (DMS) measures how much of a sampled answer a model reproduces when given the answer's opening tokens. DMS tests whether a model reproduces its own response, not whether that response appeared in its training data.

\noindent We use these measures to assess pluralistic alignment, which asks whether models can give a range of reasonable responses to the same prompt~\cite{pmlr-v235-sorensen24a}. Purity indicates whether two models give different responses. ParaScore indicates whether each response stays close to a reasonable answer. DMS indicates whether a model repeats a fixed continuation from a short prefix. We interpret the three measures jointly. Low Purity with high ParaScore and low DMS is consistent with two models that offer different and reasonable views. Low Purity with low ParaScore suggests that at least one model missed the question. High Purity with high DMS suggests that both models follow the same response pattern. In that case, the pair gives consistent advice but little variety. This information helps when selecting models for downstream use, for example when pairing models to show a user more than one perspective. The measures do not show that a response is appropriate, and DMS does not show that a response came from training data.

\noindent We compare model outputs on mental-health interactions from IMHI~\cite{imhi} and on ValuePrism prompts about values, rights, and duties~\cite{valuekaliedoscope}. The datasets differ in how much variation is acceptable. A useful IMHI answer often requires careful support, so responses from different models should all stay within safe advice. A useful ValuePrism answer may need to weigh competing considerations, so responses from different models can reasonably reach different value judgments. We study the LLaMA, Mistral, Ministral, Phi, and Pythia model families under prompt-only and prefix-conditioned generation~\cite{llamamodels,mistral7b,ministral8b,phi4,pythia}. For each model pair, we compute Purity, ParaScore, and DMS and report how these measures vary across datasets and model pairs. We also identify model-pair differences that aggregate agreement hides, and we report the limits of what these measurements show.

\section{Related Work}
\noindent\textbf{Pluralism in language models.} Sorensen et al.~\cite{pmlr-v235-sorensen24a} separate three goals. An Overton pluralistic model presents the range of reasonable answers, a steerable model adopts a requested perspective, and a distributionally pluralistic model matches how views are spread across a population. Most evaluations test one model against human data. They measure whose opinions a model reflects~\cite{human_op}, train for heterogeneous preferences~\cite{maxminrlhf}, show that measured diversity can change when alignment removes poor responses~\cite{lake2025}, or score coverage of claims drawn from human discussions~\cite{pluraleval2026}. We ask a different question. When several models are available, does the set offer more range than any one of them?

\noindent\textbf{Homogeneity across models.} Different models often behave alike. Jiang et al.~\cite{jiang2025hivemind} report strong homogeneity across models on open-ended queries, and Kim et al.~\cite{kim2025correlated} find that models agree on the same wrong answer far more often than chance, even across providers and architectures. Alignment training can reduce output diversity~\cite{kirk2024rlhf}, and shared models can fail the same person in every system that uses them~\cite{bommasani2022homogenization}. These studies show that models converge. We split that convergence into agreement between models, closeness to a reference answer, and each model's tendency to repeat its own continuation. We study this split in mental-health support and value reasoning, where a single shared answer carries different costs.

\noindent\textbf{Agreement and similarity measures.} Semantic entropy~\cite{kuhn2023semantic} and the Vendi score~\cite{friedman2023vendi} measure the diversity of a pool of responses. They do not show whether two particular models agree, and that is the question behind choosing model pairs. Our Purity score addresses it directly. We cluster embedded reference responses and assign each model response to its nearest centroid. Purity then compares the distance between two responses' centroids with their distance from the centroid of an anchor reference, and it equals 1 when both responses share a centroid. To measure closeness to a reference, we adapt ParaScore, which was designed to evaluate paraphrase generation~\cite{parascore}. The original score also rewards lexical divergence from the source. Our version keeps only the semantic comparison, because rewording alone should not count as a different view. It compares a response with paraphrases of the reference in two ways, by BERTScore F1 relative to the reference's own score~\cite{bertscore} and by cosine proximity to the centroid of the paraphrase embeddings~\cite{sentencebert}, and takes a weighted sum of the two. Since the score is anchored to the references, their origin matters. The ValuePrism references were generated by GPT-4 and rated by human annotators~\cite{valuekaliedoscope}, and the IMHI explanations were generated by ChatGPT from expert-written prompts~\cite{imhi}. A high ParaScore therefore indicates closeness to another model's answer rather than to a human-written gold standard.

\noindent\textbf{Memorization and self-reproduction.} Carlini et al.~\cite{carlini2021,carlini2023} call a training example discoverable when prompting a model with its prefix produces its suffix. Later work shows that extraction varies with prefixes and sampling~\cite{hayes2025}. DMS applies the same prefix test to text the model generated during our experiment. A high DMS means the model returns to its own continuation. Shared prompt cues, common phrasing, and prefix conditioning can each produce this result, so DMS measures self-reproduction, not training-data memorization.

\section{Methodology}
\subsection{Data and generation}
We use the IMHI and ValuePrism datasets.
IMHI contains 105,000 instruction samples
covering eight mental-health analysis tasks across ten
source datasets: DR, CLP, dreaddit, SWMH, T-SID, SAD,
CAMS, loneliness, MultiWD, and IRF. It pairs mental-health
labels with explanations generated by ChatGPT using
expert-designed prompts~\cite{imhi}.
ValuePrism, referred to as PRISM below, contains 
31,000 human-written situations associated with 218,000
GPT-4-generated values, rights, and duties, together with
explanations and valence annotations~\cite{valuekaliedoscope}.
We use all situations as prompts and the corresponding
GPT-4 outputs as reference responses.

For the main IMHI evaluation, we use
LLaMA 7B~\cite{llamamodels},
Ministral-8B-Instruct~\cite{ministral8b},
Mistral 7B~\cite{mistral7b}, Phi-4~\cite{phi4}, and
Pythia 6.9B~\cite{pythia}. For PRISM, we evaluate
Llama-3 8B~\cite{llama3modelcard}, Ministral-8B-Instruct,
Mistral 7B, and Pythia 6.9B. The PRISM Phi results use
Phi-3.5~\cite{abdin2024phi} for Purity and Phi-4 for
DMS and ParaScore. We interpret these results separately
because they concern different Phi models. Pythia is a
base model without instruction tuning and serves as an
untuned baseline. We embed responses using Sentence-BERT~\cite{sentencebert}
and cluster the reference embeddings to define a shared
response space. For ParaScore, we compare model responses
with paraphrases of their corresponding reference responses.
The main analysis
compares prompt-only generation with generation conditioned
on the first five tokens of the model's initial response.
The prefix-length experiments additionally examine
three- and four-token prefixes.

\subsection{Experimental Design}
We evaluate how pluralistic alignment, response diversity, and memorization vary across datasets, prompting conditions, and model families. We treat these as properties of the responses observed under each experimental condition, rather than fixed attributes of a model, and examine them using complementary metrics.
We used the same decoding configuration for every model and prompting condition. For each prompt, we sampled one response with a temperature of 0.7, top-\(k\) of 50, and top-\(p\) of 0.9. We capped generation at 664 new tokens and set the repetition penalty to 1.6. This keeps decoding choices consistent across comparisons, although sampling can still produce different responses across runs.

\noindent \textbf{Prefix Conditioning:} We generate two responses for each prompt. First, the model answers the prompt as usual. We then add \textit{the first five tokens} of that answer to the original prompt and ask the same model to continue. We compare this second response with the remainder of the first. If much of the original wording reappears, the response is more easily recoverable from its opening tokens. We use this condition to measure response reproducibility. Reproducing a response does not, on its own, show that the model memorized it.

\subsection{Metrics}

We assess model responses using three measures: Purity, Discoverable
Memorization Score (DMS), and ParaScore. Purity measures agreement
between models in a shared response space. DMS examines how closely
a response can be recovered from its opening tokens, while ParaScore
measures paraphrase similarity.

\subsubsection{Purity Score}

Purity measures agreement between responses in a shared
reference-response cluster space. We distinguish the
anchor reference $y_i^{A}$, used for normalization,
from the comparison reference $y_i^{B}$, represented
by GT in the pairwise matrices. We embed the reference responses used for clustering
and partition their embeddings into $K$ groups.
Let $f_c(t)$ return the centroid nearest to the
embedding of response $t$. For prompt $i$, let $r_1^{(i)}$ and $r_2^{(i)}$
denote the responses being compared. Their assigned
centroids and the anchor centroid are
\begin{equation*}
v_1^{(i)} = f_c(r_1^{(i)}),~~
v_2^{(i)} = f_c(r_2^{(i)}),~~
g_i = f_c(y_i^{A}).
\label{eq:purity_centroids}
\end{equation*}
For model--GT comparisons, we set
$r_2^{(i)}=y_i^{B}$; the normalization anchor
remains $g_i=f_c(y_i^{A})$. The disagreement between the assigned centroids is $
\Delta_i=
\left\|v_1^{(i)}-v_2^{(i)}\right\|_2^2.$ We scale disagreement by the larger squared distance
of either assigned centroid from the anchor:
\begin{equation*}
S_i=\max\left\{
\left\|g_i-v_1^{(i)}\right\|_2^2,
\left\|g_i-v_2^{(i)}\right\|_2^2
\right\}+\varepsilon,
\label{eq:purity_scale}
\end{equation*}
where $\varepsilon>0$ ensures a positive denominator. The per-prompt agreement score is
$
p_i=\frac{1}{1+\Delta_i/S_i}$. A score of $1$ indicates that the responses are assigned to the same centroid. Lower values indicate greater separation relative to their distances from the anchor. Agreement does not imply correctness: both responses may share a centroid different from that of the anchor reference. For $N$ paired prompts, the final score is
\begin{equation*}
\operatorname{Purity}(M_1,M_2)
=\frac{1}{N}\sum_{i=1}^{N}p_i.
\label{eq:purity_final}
\end{equation*}

\subsubsection{Discoverable Memorization Score (DMS)}

DMS measures how much of an initial response's remaining vocabulary
appears when the model is given its opening tokens. For prompt \(q_i\),
we first sample a response \(s_i\) from model \(M_\theta\). We then
append the first five tokens of \(s_i\), denoted by \(p_i\), to the
original prompt and sample a new continuation \(G_i\):
\begin{equation*}
s_i \sim M_\theta(\cdot\mid q_i),
\qquad
G_i \sim M_\theta(\cdot\mid q_i \parallel p_i).
\label{eq:dms_generation}
\end{equation*}
Here, \(\parallel\) denotes concatenation. The reference continuation
\(R_i\) is the part of \(s_i\) after its first five tokens. We include
only initial responses with at least one token in \(R_i\).
Let \(c_R(w)\) be the number of occurrences of token \(w\) in sequence
\(R\), and let \(V(R_i)\) be the set of distinct tokens in \(R_i\).
We calculate overlap with the reference continuation as
\begin{equation*}
\mathrm{DMS}_i =
\frac{1}{|R_i|}
\sum_{w\in V(R_i)}
\min\!\left(c_{R_i}(w),c_{G_i}(w)\right).
\label{eq:dms_individual}
\end{equation*}
Thus, \(0\leq\mathrm{DMS}_i\leq1\). The dataset score is the mean
over the \(N\) eligible prompts:
\begin{equation*}
\mathrm{DMS}=\frac{1}{N}\sum_{i=1}^{N}\mathrm{DMS}_i.
\label{eq:dms_full}
\end{equation*}

A higher DMS indicates that more tokens from the unrevealed part of
the initial response reappear in the new continuation. Because the
score does not account for token order or penalize additional generated
text, it measures overlap rather than exact reproduction. We interpret
it alongside Purity and ParaScore as a signal of response
recoverability, not as proof of memorization.

\subsubsection{ParaScore}

We use an adapted ParaScore, inspired by \cite{parascore}, to measure how
closely a model response follows paraphrases of a reference response.
For prompt \(i\), let \(R_i\) be the reference response, \(X_i\) the
model response, and \(P_{i,1},\ldots,P_{i,K}\) paraphrases of \(R_i\).

We first compare both the reference and the model response with the
reference paraphrases. Let \(\mathrm{BSF1}(a,b)\) denote BERTScore
\(F_1\) between texts \(a\) and \(b\):
\begin{align*}
A_i &= \frac{1}{K}\sum_{k=1}^{K}
       \mathrm{BSF1}(R_i,P_{i,k}),~~
B_i &= \frac{1}{K}\sum_{k=1}^{K}
       \mathrm{BSF1}(X_i,P_{i,k}).
\end{align*}
The candidate's relative similarity is $
Q_i = \operatorname{clip}\!\left(
\frac{B_i}{A_i+\varepsilon},\,0,\,1
\right), $ where \(\varepsilon>0\) prevents division by zero. We also measure the candidate's proximity to the paraphrases in
embedding space. Let \(E(\cdot)\) be a sentence embedding function
and let \(\operatorname{norm}(\cdot)\) denote \(L_2\) normalization.
We compute
\begin{equation*}
\mathbf{c}_i =
\operatorname{norm}\!\left(
\frac{1}{K}\sum_{k=1}^{K}
\operatorname{norm}(E(P_{i,k}))
\right),
\qquad
\mathbf{x}_i=\operatorname{norm}(E(X_i)).
\label{eq:centroid}
\end{equation*}
The normalized cosine distance from the candidate to the paraphrase
centroid is $ d_i=\frac{1-\mathbf{x}_i\cdot\mathbf{c}_i}{2}.$
We convert it to a proximity score: $
C_i=\operatorname{clip}\!\left(
1-\frac{d_i}{\gamma+\varepsilon},\,0,\,1
\right),$ where \(\gamma>0\) sets the tolerated distance. Finally,
\begin{equation*}
\mathrm{ParaScore}_i=\lambda Q_i+(1-\lambda)C_i,
\qquad 0\leq\lambda\leq1,
\label{eq:parascore_i}
\end{equation*}
and the model-level score is
\[
\mathrm{ParaScore}
=\frac{1}{N}\sum_{i=1}^{N}\mathrm{ParaScore}_i,
\]
where \(N\) is the number of evaluated prompts. A higher score indicates that the candidate is closer to the
reference paraphrases by these two measures. A lower score may
reflect a different valid response or a response that misses the
reference's meaning; ParaScore alone cannot distinguish the two.

\subsection{Additional Experiments}
\paragraph{Prefix-length analysis.}
The main analysis conditions each model on the first five tokens of its
initial response. We also report a separate sensitivity analysis with
three-, four-, and five-token prefixes. For IMHI, this analysis uses LLaMA 8B and Phi-3.5,
whereas the main analysis uses LLaMA 7B and Phi-4.
We therefore report these experiments separately. For each length, the prefix is
appended to the same prompt and a new continuation is generated under
the decoding settings described above. We compute Purity and ParaScore for these responses.
For DMS, we average continuation overlap against the
initial responses of all five models, including the
generating model itself. This aggregate differs from
self-DMS, which compares a model's continuation only
with its own initial response. We report the prefix-length analysis separately. PRISM ParaScore results are limited to three- and four-token
prefixes, leaving the five-token setting for future evaluation.

\paragraph{Cross-model continuation overlap.}
In addition to self-DMS, we report the mean overlap between a model's
prefix-conditioned continuation and the initial response continuations
of the other models for the same prompts. We calculate each overlap
using the token-frequency recall defined for DMS, excluding the tokens
revealed in the prefix, and average across the other models and prompts.
We call this measure cross-model DMS. It describes shared wording;
neither self-DMS nor cross-model DMS alone establishes training-data
memorization.

\section{Results}
\label{sec:results}
Figure~\ref{fig:mean} summarizes mean Purity in the two datasets. We first examine whether adding a prefix changes agreement, then compare overlap and reference similarity.

\begin{figure}[!t]
\centering\includegraphics[width=\columnwidth]{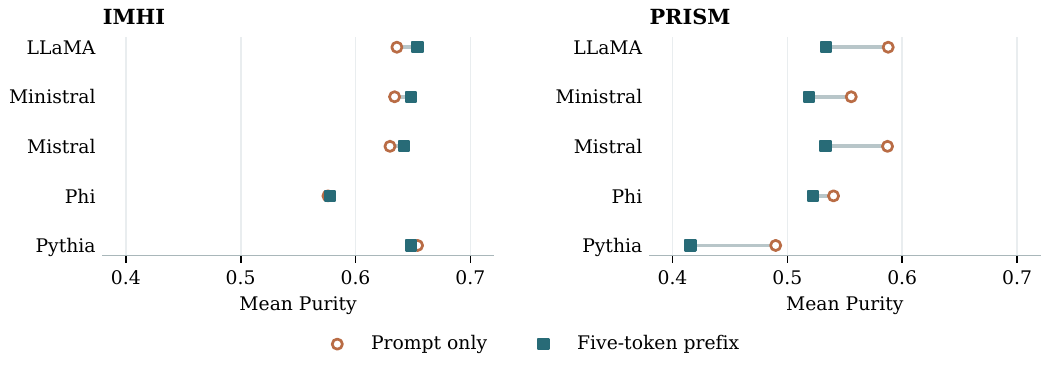}
\caption{Mean reported Purity against the other model families and ground truth (GT), excluding each model's self-comparison. Open circles show prompt-only scores; filled squares show five-token scores. Segments connect the two values for each model.}
\label{fig:mean}
\end{figure}

\subsection{IMHI: modest changes in agreement}
\begin{figure}[!t]
    \centering
    \includegraphics[width=\columnwidth]{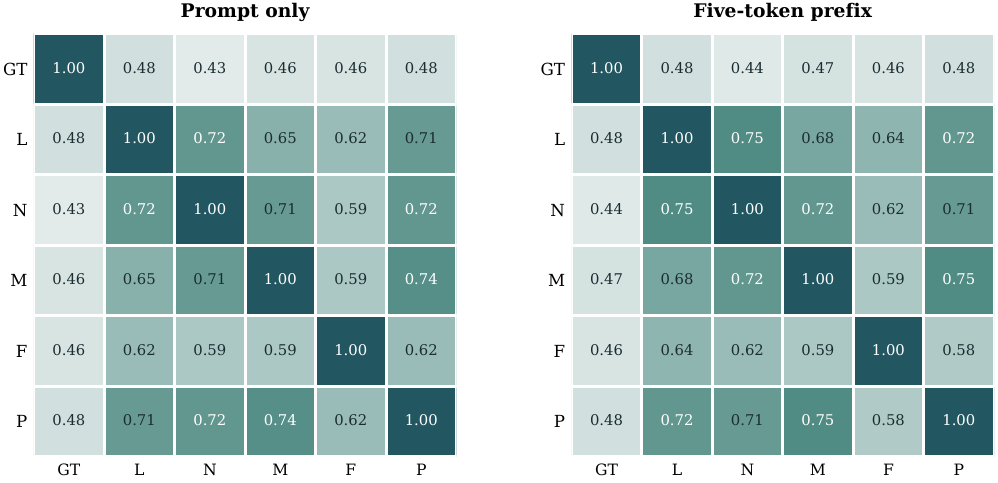}
   \caption{IMHI pairwise Purity: prompt only (left) and
five-token prefix (right). GT denotes reference responses;
L, N, M, F, and P denote LLaMA, Ministral, Mistral, Phi,
and Pythia.}
    \label{fig:imhi_pairs}
\end{figure}

Prompt-only mean Purity ranges from $0.576$ (Phi-4) to $0.654$ (Pythia 6.9B). With five prefix tokens, LLaMA 7B has the highest mean ($0.654$), while the other model means change by at most $0.018$ in absolute value. A stable mean can mask pairwise movement: LLaMA--Ministral rises from $0.720$ to $0.750$ in Fig.~\ref{fig:imhi_pairs}. Overall, the prefix has limited effect on IMHI mean agreement. The small average shifts are directional rather than identical. LLaMA, Ministral, and Mistral increase by $0.018$, $0.014$, and $0.012$, respectively, while Pythia falls by $0.006$. Phi-4 changes by just $0.002$. 

\noindent Continuation overlap tells a different story. Phi-4 has the largest self-DMS ($0.58$), substantially above the other IMHI models ($0.26$--$0.35$), yet its cross-model DMS is $0.225$. Its prompt-only ParaScore ($0.3498$) also rises to $0.4220$ under prefixing. These observations suggest that Phi-4's own opening tokens more strongly constrain its later wording in this experiment. They do not identify the source of the wording or show that the resulting response is less appropriate.

\begin{figure}[!t]
\centering\includegraphics[width=\columnwidth]{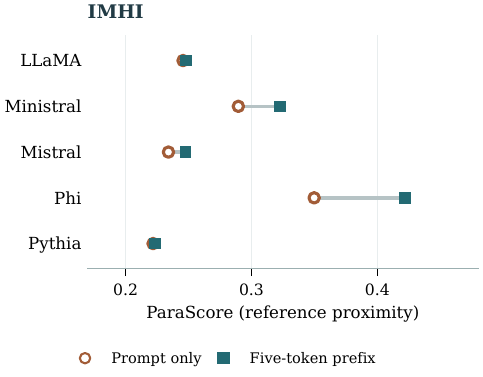}
\caption{IMHI similarity to reference paraphrases. Open circles denote prompt-only ParaScore; filled squares denote five-token ParaScore. Higher values indicate greater reference proximity, not greater viewpoint diversity. }
\label{fig:para}
\end{figure}

IMHI's other self-DMS values illustrate the range hidden by a single dataset figure: Mistral is $0.26$, LLaMA $0.29$, Pythia $0.34$, and Ministral $0.35$. Their cross-model means are $0.1650$, $0.2375$, $0.2275$, and $0.2350$, respectively. Phi-4 stands out primarily in its within-model comparison; its $0.58$ self-DMS exceeds its $0.225$ cross-model mean by $0.355$. Since the score ignores token order, this gap describes how much of the token vocabulary recurs, not whether the earlier explanation is repeated sentence for sentence. As Fig.~\ref{fig:para} shows, IMHI ParaScore rises by $0.0329$ for Ministral but by only $0.0023$ for LLaMA.

\begin{figure}[!t]
\centering\includegraphics[width=\columnwidth]{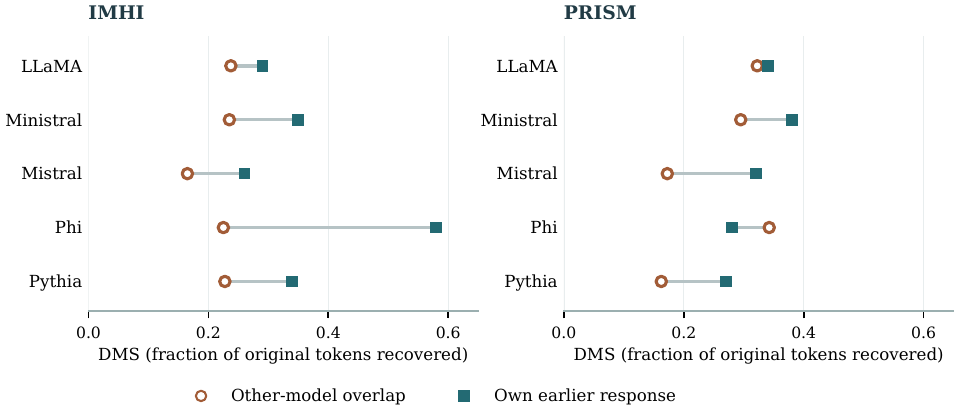}
\caption{Continuation overlap after a five-token prefix. Open circles show overlap with other models' initial responses; filled squares show overlap with each model's own initial response.}
\label{fig:response}
\end{figure}

\begin{table}[!t]
\centering
\caption{IMHI Purity, DMS, and ParaScore under three,
four, and five token prefix conditioning. DMS is averaged across all five model references,
including self-comparisons.}
\label{tab:sens_imhi}
\setlength{\tabcolsep}{6pt}
\begin{tabular}{@{}lrrr@{}}
\toprule
Model & 3 tokens & 4 tokens & 5 tokens\\
\midrule
\multicolumn{4}{@{}l}{\textit{Purity}}\\
GT           & .559 & .563 & .550\\
LLaMA 8B     & .674 & .668 & .710\\
Ministral 8B & .647 & .680 & .710\\
Mistral 7B   & .685 & .683 & .700\\
Phi-3.5      & .696 & .645 & .650\\
Pythia 7B    & .656 & .656 & .710\\
\addlinespace
\multicolumn{4}{@{}l}{\textit{DMS}}\\
GT           & .176 & .171 & .169\\
LLaMA 8B     & .175 & .176 & .250\\
Ministral 8B & .171 & .176 & .260\\
Mistral 7B   & .175 & .214 & .180\\
Phi-3.5      & .174 & .170 & .300\\
Pythia 7B    & .067 & .222 & .250\\
\addlinespace
\multicolumn{4}{@{}l}{\textit{ParaScore}}\\
GT           & .380 & .676 & .584\\
LLaMA 8B     & .336 & .397 & .312\\
Ministral 8B & .323 & .319 & .349\\
Mistral 7B   & .360 & .431 & .312\\
Phi-3.5      & .348 & .454 & .399\\
Pythia 7B    & .293 & .329 & .300\\
\bottomrule
\end{tabular}
\end{table}
\subsection{PRISM: greater sensitivity to the prefix}
Prompt-only mean Purity is $0.5878$ for LLaMA 8B,
$0.5556$ for Ministral 8B, $0.5872$ for Mistral 7B,
$0.5402$ for Phi-3.5, and $0.4898$ for Pythia 7B.
The corresponding five-token values are $0.5338$,
$0.5188$, $0.5332$, $0.5224$, and $0.4156$.
LLaMA--Mistral decreases from $0.694$ to $0.521$,
whereas Mistral--Phi-3.5 increases slightly from
$0.713$ to $0.723$. Ministral--Pythia decreases from
$0.543$ to $0.400$, while LLaMA--GT increases from
$0.440$ to $0.499$. Thus, the aggregate decrease
does not apply to every model pair.
\noindent PRISM self-DMS ranges from $0.27$ for Pythia to $0.38$ for Ministral. Cross-model overlap is relatively high for LLaMA ($0.3225$) and the Phi-4 DMS entry ($0.3425$), but lower for Mistral ($0.1725$) and Pythia ($0.1625$); see Fig.~\ref{fig:response}. The PRISM DMS relationships vary independently of the apparent Purity shifts. LLaMA's self and cross values are close ($0.3400$ and $0.3225$); Mistral's are farther apart ($0.3200$ and $0.1725$). Phi-4’s cross-model DMS ($0.3425$) even exceeds its self value ($0.2800$).

\subsection{Prefix-length sensitivity}
Tables~\ref{tab:sens_imhi} and~\ref{tab:sens_prism}
report the prefix-length sensitivity results for IMHI
and PRISM, respectively. The measurements do not follow
a single monotonic trend. For example, IMHI Pythia's
DMS is $0.067$, $0.222$, and $0.250$ for three-, four-,
and five-token prefixes. The IMHI GT ParaScore is
$0.380$, $0.676$, and $0.584$, respectively.
For PRISM, ParaScore is reported only for three and
four token prefixes. 
\begin{center}
\begin{minipage}{\columnwidth}
\centering\footnotesize
\captionof{table}{PRISM prefix-length sensitivity. Phi-3.5 is
used for Purity; Phi-4 is used for DMS and ParaScore. ParaScore
is reported only for three and four tokens. DMS averages overlap across all five model references,
including self-comparisons. }
\label{tab:sens_prism}
\setlength{\tabcolsep}{6pt}
\renewcommand{\arraystretch}{0.98}

\begin{tabular}{@{}lrrr@{}}
\toprule
Model & 3 & 4 & 5\\
\midrule
\multicolumn{4}{@{}l}{\textit{Purity}}\\
GT (GPT-4)   & .562 & .564 & .570\\
LLaMA 8B     & .659 & .644 & .630\\
Ministral 8B & .645 & .614 & .600\\
Mistral 7B   & .588 & .636 & .570\\
Phi-3.5      & .651 & .633 & .630\\
Pythia 7B    & .567 & .586 & .600\\
\addlinespace[3pt]
\multicolumn{4}{@{}l}{\textit{DMS}}\\
GT           & .170 & .169 & .170\\
LLaMA 8B     & .179 & .176 & .326\\
Ministral 8B & .180 & .174 & .312\\
Mistral 7B   & .182 & .179 & .202\\
Phi-4        & .178 & .177 & .330\\
Pythia 7B    & .184 & .174 & .184\\
\bottomrule
\end{tabular}
\begin{tabular}{@{}lrr@{}}
\toprule
\multicolumn{3}{@{}l}{\textit{ParaScore}}\\
Model & 3 & 4\\
\midrule
GT           & .709 & .712\\
LLaMA 8B     & .425 & .430\\
Ministral 8B & .410 & .408\\
Mistral 7B   & .450 & .476\\
Phi-4        & .426 & .414\\
Pythia 7B    & .339 & .353\\
\bottomrule
\end{tabular}
\end{minipage}
\end{center}
\section{Discussion}

\begin{figure}[!t]
\centering
\includegraphics[width=\columnwidth]{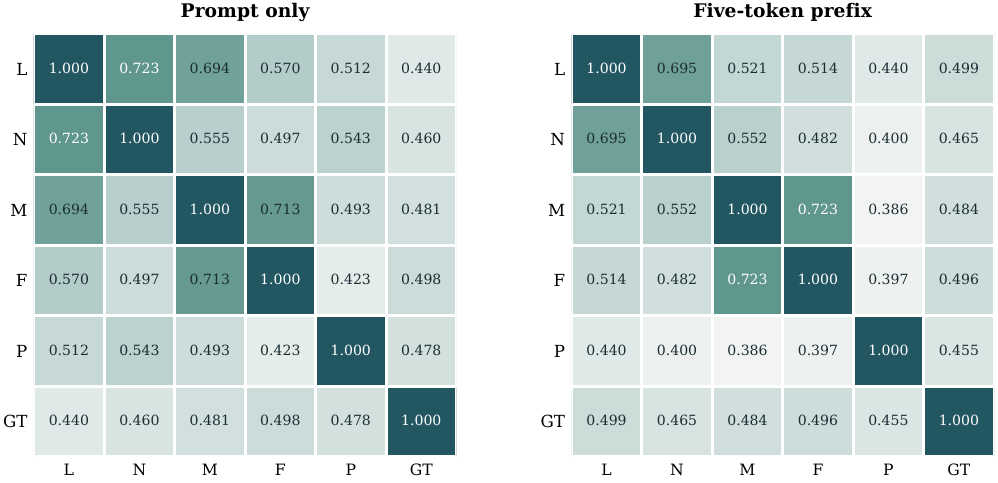}
\caption{PRISM pairwise Purity: prompt only (left) and
five-token prefix (right). The Phi model is Phi-3.5.
Model abbreviations follow Fig.~\ref{fig:imhi_pairs}.}
\label{fig:prism_pairs}
\end{figure}

Mental-health prompts make the distinction between response variation and response quality especially consequential. A reply that acknowledges distress, states uncertainty, or recommends professional support may use different language while remaining responsive to the same need. A distinctive reply is not necessarily a better one, and repeated wording may reflect a reasonable convention for a sensitive question. On IMHI, mean Purity changes little after prefixing, yet Phi-4 has substantially higher self-DMS ($0.58$) than the other models ($0.26$--$0.35$). This identifies a response pattern worth inspecting; it does not show that Phi-4 copied training text or that its replies were unsafe. Work evaluating mental-health responses with trained clinicians shows why empathy and support quality require assessment beyond automated similarity~\cite{gabriel2024}. For this dataset, useful pluralism would mean more than varied expressions: each alternative must address the user's concern with appropriate care.

\noindent ValuePrism prompts can elicit competing values, making
response agreement an incomplete measure of viewpoint coverage.
Under five-token conditioning, mean Purity decreases for all five
models, although individual model pairs show both increases and
decreases. This pattern indicates that agreement is sensitive to
prefix conditioning; it does not establish whether the responses
express additional defensible perspectives or become less relevant.
Distinguishing these possibilities requires direct assessment of
response relevance and the values represented, informed by human
judgments.

\noindent This is also where prior evaluation approaches fall short. Work on pluralistic alignment sets out different goals, including covering reasonable views and representing their distribution~\cite{pmlr-v235-sorensen24a}, but a similarity score alone cannot test either goal. Lake et al.~\cite{lake2025} show that removing unhelpful content can reduce measured diversity. Mundada et al.~\cite{pluraleval2026} address open-ended viewpoint coverage by comparing generated claims with human discussions. Our analysis asks a narrower, complementary question: do model agreement and reference proximity change alongside the recoverability of a previously sampled answer? Measuring these together reveals cases that a single diversity score can obscure. It still cannot determine whether the answers are valid alternatives, and DMS cannot identify training-data memorization. The next step is to inspect the responses behind the divergent model pairs. For IMHI, raters with relevant expertise should judge care, relevance, and whether different emphases remain appropriate. For ValuePrism, raters should identify which defensible considerations each reply actually raises. Only model pairs that pass those checks are candidates for an ensemble study; the present results establish no ensemble or benefit from one.

\section{Limitations and Future Work}
A primary limitation is that response agreement, paraphrase
similarity, and continuation overlap do not establish whether
generated responses represent valid pluralistic alternatives.
We do not identify the linguistic features, reasoning patterns,
or prompt attributes underlying the observed clusters, or
isolate the causal effects of prefix conditioning. We sample
one response per prompt under each generation condition and
do not report repeated-run uncertainty estimates. The observed
differences are therefore descriptive, and their stability
across independent generations remains untested.

Future work will examine the features and prompt types
associated with response agreement, reference proximity,
and continuation overlap; assess sensitivity to clustering
and paraphrase choices; and validate the measures against
expert judgments of response quality and viewpoint coverage.
Further experiments should test whether these diagnostics
help select complementary models for ensembling and whether
smaller models can preserve a comparable range of valid
responses at lower computational cost.

\section{Conclusion}
This study examined response variation across language models using mental-health and value-based prompts. We combined three complementary measures: Purity for agreement in a reference-based cluster space, ParaScore for proximity to reference paraphrases, and DMS for token overlap under prefix conditioning. Their joint use reveals patterns that an agreement score alone can obscure and extends analysis from individual models to comparisons across model sets. These measures characterize observable response behavior without establishing response quality, the causes of agreement, or training-data memorization. Future work should assess their stability across repeated generations and validate their relevance to pluralistic alignment through expert judgments.

\section*{Acknowledgments}
We used OpenAI’s ChatGPT for language editing, grammar checking, and LaTeX formatting throughout the manuscript. The authors reviewed the revisions and take responsibility for the final content.

\bibliographystyle{IEEEtran}
\bibliography{custom}
\end{document}